%% file: main.tex
\pdfoutput=1
\documentclass{article}
\PassOptionsToPackage{hyphens}{url}
\usepackage{microtype}
\usepackage{graphicx}
\usepackage{subcaption}
\usepackage{amsmath}
\usepackage{booktabs}
\usepackage{multirow}
\usepackage{tabularx}
\usepackage{enumitem}
\usepackage{placeins}
\usepackage{needspace}
\usepackage{hyperref}

\makeatletter
\newif\if@sphave
\IfFileExists{forloop.sty}{\@sphavetrue}{\@sphavefalse}
\if@sphave\else
  \RequirePackage{ifthen}
  \expandafter\def\csname ver@forloop.sty\endcsname{}
  \newcommand{\forloop}[5][1]{\setcounter{#2}{#3}\ifthenelse{#4}{#5\addtocounter{#2}{#1}\forloop[#1]{#2}{\value{#2}}{#4}{#5}}{}}
\fi
\makeatother
\usepackage[preprint]{icml2027}
\hypersetup{pdfsubject={Preprint}}

\newcommand{\papertitle}{The Universal Alphabet: LLMs' Solution to Multilinguality}
\setlist{nosep,leftmargin=1.2em}
\newcommand{\figorbox}[3]{\includegraphics[width=#2]{#1}}

\newcommand{\gl}[1]{\raisebox{-0.25em}{\includegraphics[height=1.15em]{figs_v2/gl_#1.pdf}}}

\icmltitlerunning{The Universal Alphabet}

\begin{document}
\twocolumn[
  \icmltitle{\papertitle}
  \begin{icmlauthorlist}
  \icmlauthor{Aadi Palnitkar}{aff1}
  \end{icmlauthorlist}
  \icmlaffiliation{aff1}{University of Maryland, College Park}
  \icmlcorrespondingauthor{Aadi Palnitkar}{apalnitk@umd.edu}
  \icmlkeywords{multilinguality, writing systems, letters, interpretability, pretraining dynamics}
  \vskip 0.3in
]
\printAffiliationsAndNotice{}

\begin{abstract}
\input{sections/abstract}
\end{abstract}

\input{sections/intro}
\input{sections/method}
\input{sections/universal}
\input{sections/crossmodel}
\input{sections/emergence}
\input{sections/related}
\input{sections/limitations}
\input{sections/conclusion}

\bibliography{refs}
\bibliographystyle{plainnat}

\newpage
\appendix
\onecolumn
\input{sections/appendix}
\end{document}

%% file: sections/abstract.tex
Large Language Models (LLMs) have, as they have grown larger, come to perform well across many languages. The best current LLMs perform very well on a wide variety of multilingual benchmarks, but we do not know how they manage to cope with these varied languages, with all their varied structures and ways of writing. Some sharing of representations across languages has been found, even early in pretraining, along with some language-specific representations, and a shared space is developed and expanded as pretraining continues. In this work we investigate how much is shared by looking at the smallest unit of writing, the letter, and testing (by replacing the ``a'' state in an ``apple'' input with that of a ``b'', or of a ``\includegraphics[height=0.655em]{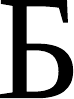}'') whether LLMs treat a letter in one script the same way as the corresponding letter in another script. We find this does not happen much (43\% within a script vs.\ 5\% across scripts at step 5k in OLMo~3 7B) to begin with for letters from other scripts, but eventually (over 90\% for OLMo~3 7B, OLMo~2 7B and Amber 7B) it does. And the cosine similarities of corresponding letters across scripts increase over the course of training (in OLMo~3). We also train some 34M--104M parameter models with and without paired data (the same text in both scripts) and see that when the scripts carry different languages, only the paired-data models reliably develop this universal alphabet.

%% file: sections/intro.tex
\section{Introduction}
\label{sec:intro}

\begin{figure}[t]
\centering
\figorbox{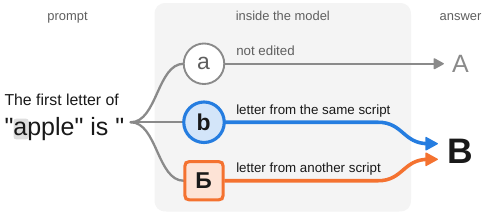}{\columnwidth}{1.3in}
\caption{\textbf{The letter swap.} Inside the model we move the state of ``apple'' toward b (same script) or Cyrillic \includegraphics[height=0.655em]{figs_v2/cyr_be.pdf} (another script) and ask for its first letter. If the swap works, the answer is ``B''.}
\label{fig:method}
\end{figure}

One LLM can process many languages, in many scripts, with many differences: different vocabularies and grammars and symbols to write them with. There is some evidence from other work suggesting that LLMs cope in part by using shared representations \citep{wendler2024llamas,dumas2025separating,korner2026meanings}. Knowing how the shared representations develop would help us to understand LLMs better, and may also be particularly important for low-resource languages, which have little LLM training data of their own to rely on.

One piece of causal evidence for shared representations comes from experiments where the state of some word being translated by an LLM (averaged across some set of language pairs) is substituted into another word's translation (between a different pair of languages) \citep{dumas2025separating}. If this causes the first word's translation to come out in the second pair's output language, then that is evidence the languages share a representation for that word. This sharing has been found to appear quite quickly in pretraining (of EuroLLM) by \citet{korner2026meanings}.

If meanings can be shared across languages, what else might be shared? Here we ask whether the smallest unit of writing, the letter, can be shared. There's nothing about the symbol ``\raisebox{-0.01em}{\includegraphics[height=0.726em]{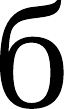}}'' to indicate that it is anything like ``b''; any link between them must come from training data. To test for such links, we take the state of some letter typed on its own in one script and nudge the state of a word input towards it, and ask what letter the word starts with. If ``apple'' is nudged towards ``\includegraphics[height=0.655em]{figs_v2/cyr_be.pdf}'', perhaps the answer will now be ``B'' (Figure~\ref{fig:method}). This shouldn't happen if each script's letter states cannot affect other scripts. If it does generally happen (for corresponding letters across scripts), then we say the scripts' letters are \emph{lined up}, and we have a \emph{universal alphabet}. LLMs, we find, learn each script's letters first, and line them up with other scripts' letters later. For small models trained on two scripts bearing different languages, \emph{paired data} (with the same text in both scripts) is what lines them up.

From experiments on eight finished open-source models, and to observe the development of sharing, seven open-source LLM training runs (with checkpoints saved from step 1k up to 1M for OLMo~3 7B), and also small models trained from scratch (to test the effect of particular training data), we can report:
\begin{enumerate}[leftmargin=1.3em]
\item \textbf{The universal alphabet spans scripts} (\S\ref{sec:universal}, Figure~\ref{fig:heat}). Letters swap across scripts with at least 87.5\% success in each finished model, and all tested scripts' letters do line up (though not equally well). Pythia 6.9B, which we only follow through training, does not quite line up its letters.
\item \textbf{It can also be transferred to other models} (\S\ref{sec:crossmodel}). Mapping a letter from one model into another model produces the new letter 90.2\% of the time on average (with the map fitted only on English).
\item \textbf{LLMs develop the universal alphabet} (\S\ref{sec:emergence}, Figure~\ref{fig:overtraining}). They first learn letters within scripts and only later across scripts: at step 5k in OLMo~3 7B there's a 38-point gap between the two. All five runs we have early checkpoints for show the across-script swap success rising before an (exploratory) test of translation of everyday nouns into English (Appendix~\ref{app:trans}).
\item \textbf{Paired data causes the universal alphabet in small models} (\S\S\ref{sec:controlled} and~\ref{sec:tri}). When the two scripts carry different languages (one being a cipher for the other), letters in 34M-parameter models do not reliably line up without paired texts, but do (at least 77\% in each seed at step 3k) when one fifth of documents are paired. Even without sharing any documents, two scripts can line up through each being paired with Latin.
\end{enumerate}

%% file: sections/method.tex
\section{Setup}
\label{sec:method}
\label{sec:models}

For our experiments we test eight open-source finished models: OLMo~3 7B \citep{olmo3}, SmolLM3 3B \citep{smollm3}, Apertus 8B \citep{apertus2025}, Qwen3 1.7B, 8B and 14B \citep{qwen3}, Gemma~4 12B \citep{gemma4} and Mistral NeMo 12B \citep{mistralnemo}. We also test seven public pretraining runs, and focus on five of them because they publish early checkpoints: OLMo~3 7B, OLMo~2 7B and 1B \citep{olmo2}, Pythia 6.9B \citep{biderman2023pythia} and Amber 7B \citep{liu2023llm360}; SmolLM3 3B and Apertus 8B publish only later ones. We call the finished models and the checkpoints together the \emph{public models}, and their tests the \emph{finished-model tests} and the \emph{checkpoint experiments}. To control the training text, we also train small models from scratch (\S\ref{sec:controlled}). For the main tests we wrote down the measure and an acceptance criterion before seeing the numbers; where a measure, grouping or letter source was chosen after looking, we call the result \emph{exploratory}.

\subsection{Swap test}
\label{sec:swap}

We build our swap test on a simple hypothesis: if we take the internal state of a word given to an LLM, move it from its first letter toward another letter (from the same script or a different one), and the LLM then answers with the new letter written in the word's script, this is causal evidence that the letters share part of their representations.

\paragraph{Reading states.} We read and edit the input to every layer between 30\% and 80\% of the model's depth. At each layer $\ell$ we standardize every state $h$, so all dimensions are on the same scale:
\begin{equation}
z = (h - \mu_\ell) \oslash \sigma_\ell .
\label{eq:std}
\end{equation}
In~\eqref{eq:std}, $\mu_\ell$ and $\sigma_\ell$ are the mean and standard deviation computed across states for English words (presented alone after a prompt consisting of a new line and then a dash) at the first token containing the word's first letter. States for letters (also presented alone) are used to compute the state associated with letter $x$ of script $s$, $T_s(x)$, via:
\begin{equation}
T_s(x) = z_s(x) - \langle z_s \rangle + z_0 ,
\end{equation}
where $z_s(x)$ is the state $z$ at the final token of $x$, $\langle z_s\rangle$ is their mean across letters of $s$, and $z_0$ is chosen to align the origins of all scripts' states. For the publicly released models, these quantities ($\mu_\ell$, $\sigma_\ell$ and the alone-states) are computed from layers at 6 different depths (30\%, 40\%, \dots, 80\%); each edited layer uses the closest depth.

\paragraph{Swap direction.} To swap in a new first letter $n$ for the old letter $o$ of a test word $w$, we first compute and normalize the vector difference between their states:
\begin{equation}
u = \frac{T_s(n) - T_s(o)}{\lVert T_s(n) - T_s(o)\rVert} ,
\end{equation}
so that $u \cdot z$ gives the projection of any state $z$ onto the $o$-to-$n$ line; $u$ depends on the pair of letters, the layer and the script $s$ the letters are typed in (the \emph{giver} script, \S\ref{sec:prompts}).

\paragraph{Target position for $w$.} Alone, letter $n$ has position $T_s(n)\cdot u$. But something's position when read alone differs from its position in the context of a prompt. From the test words we can measure the difference between these two positions (averaged over test words):
\begin{equation}
\bar c = \langle z \rangle_{\text{prompt}} \cdot u , \qquad \bar m = \langle z \rangle_{\text{alone}} \cdot u ,
\end{equation}
where $\langle z\rangle_{\text{prompt}}$ is computed over all tokens of all test words in all prompts (for that giver script and word language), and $\langle z\rangle_{\text{alone}}$ over the first-letter tokens of the test words read alone (as for $\mu_\ell$). Then $\bar c - \bar m$ tells us how much extra $u$-position a prompt contributes (including the difference between a word's average and first-letter-token positions), so we can swap out the word's average alone-position $\bar m$ and add in $n$'s:
\begin{equation}
t = T_s(n)\cdot u + (\bar c - \bar m) .
\end{equation}
We assume letters and words receive the same boost from prompts; we do not attempt to measure the boost for letters.

\paragraph{Swap.} For each token of $w$, we adjust its state $z$ by removing its $u$-position and setting it to $t$:
\begin{equation}
z \leftarrow z - (z \cdot u)\,u + t\,u
\end{equation}
(which can also be written $z \leftarrow z + (t - z\cdot u)\,u$). Thus all tokens of $w$ end up at position $t$, with no change off the $o$-to-$n$ line. We then map back to unstandardized states via $h = \mu_\ell + \sigma_\ell \odot z$. Generated tokens are not adjusted. Moving to position $t$ (derived from $n$ typed alone) takes us several times farther along $u$ than the gap between words with initial letters $o$ and $n$ (Appendix~\ref{app:method}).

\begin{table}[t]
\centering\small
\caption{\textbf{One swap direction per script.} For the English word ``lamp'', each swap direction runs between the states of two letters typed alone in one script. The answer counts only if it is D. Latin gives the within-script test, the other scripts the across-script test.}
\label{tab:push}
\setlength{\tabcolsep}{4.2pt}
\begin{tabular}{@{}lccccc@{}}
\toprule
Direction from & Latin & Cyrillic & Greek & Arabic & Hebrew \\
\midrule
Letters & D$\,-\,$L & \gl{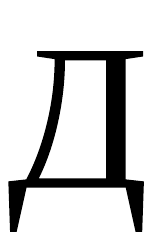}$\,-\,$\gl{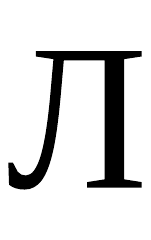} & \gl{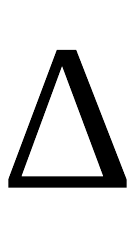}$\,-\,$\gl{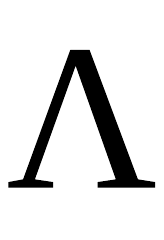} & \gl{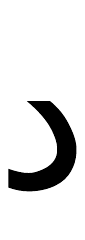}$\,-\,$\gl{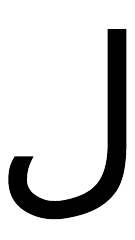} & \gl{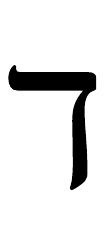}$\,-\,$\gl{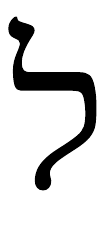} \\
Answer & D & D & D & D & D \\
\bottomrule
\end{tabular}
\end{table}

\subsection{Experimental setup}
\label{sec:prompts}

We test swapping in letters from different scripts (the giver script) for the first letter of words written in various scripts (within-script tests: same script as giver; across-script tests: different), and look for answers in various scripts (Table~\ref{tab:push}). In the checkpoint experiments, words are taken from English, Russian, Greek, Persian, Hebrew and Bengali (6 scripts: Latin, Cyrillic, etc.), and in the finished-model tests, a few more are added (Appendix~\ref{app:finished}). Each prompt contains two examples and then the test word (shown here for English words in the checkpoint experiments):
\begin{quote}\small\ttfamily
The first letter of "apple" is "A".\\
The first letter of "yellow" is "Y".\\
The first letter of "\{w\}" is "
\end{quote}
We use greedy generation, and only count an answer as correct if its first character matches the new letter (written in the word's script). In the checkpoint experiments, a few other characters are allowed as well (e.g.\ Hebrew shin in place of samekh; Appendix~\ref{app:strict}), but not in the finished-model tests. Only \emph{untouched} test words (set aside before we developed the method, and only included if answered correctly without intervention) are used; words used to develop the method are termed \emph{practice} words. For each word, we draw a new letter at random, from among the shared letters of the two scripts that begin some test word (Appendix~\ref{app:letters}). Altogether, the across-script tests cover 574 (old letter, new letter) pairs across the 8 languages of the finished-model tests and 233 across the 6 languages of the checkpoint experiments (both for OLMo~3). Results pool these pairs to report what fraction of answers gave the new letter.

\subsection{Control experiments}
\label{sec:controls}

\emph{Wrong-key} controls apply the same intervention, but targeting some other letter (and still scoring against the new letter). In finished-model tests, both old and new letters are replaced by a fixed permutation of the giver script's letters. This control remains near zero for all finished models and checkpoints, and for the small models from step 1k onward (Appendix~\ref{app:method}, Table~\ref{tab:finished}). Finished models are also tested with an intervention that shifts words the same distance along a random direction. As an intervention along one direction may succeed by making use of some otherwise-unused pathway through the model \citep{makelov2023subspace}, we also examine the sharing of letters between scripts without intervention, via the cosine similarity of their representations (Figures~\ref{fig:cosfin} and~\ref{fig:cos}).

%% file: sections/universal.tex
\section{Universal Across Scripts}
\label{sec:universal}
\label{sec:finished}

First we consider whether, in the final models, swapping in a letter from some script X has the same effect on words written in some other script Y as it does on words written in script X. If so, then swapping in a direction should work regardless of whether X or Y was actually used to find it. In particular, we can test whether the Cyrillic, Greek, Arabic and Hebrew directions from Table~\ref{tab:push} also work to make the model answer D for the English word ``lamp''. In fact, for each of eight final models, we can test this for nearly every choice of eight scripts swapped in and eight languages of the untouched word. The result is evaluated more strictly than for the checkpointed models (Appendix~\ref{app:finished}).

\begin{figure}[t]
\centering
\includegraphics[width=\columnwidth]{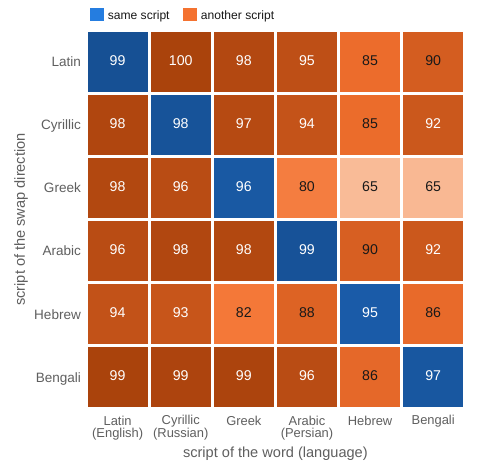}
\caption{\textbf{A swap direction from one script moves words of another.} Each cell applies swap directions built from letters of the row's script to words of the column's script (language in brackets) and gives the answers that name the new letter (\%), averaged over the eight finished models, for the six scripts of the checkpoint experiments. Blue: directions from the word's own script.}
\label{fig:heat}
\end{figure}

All tested pairs of scripts do indeed correspond in this way. The swap-in directions for all eight scripts, applied to the final models, produce the correct initial letter at least 87.5\% of the time in each of the eight models, pooled over all pairs of different scripts (see Table~\ref{tab:finished} for the results for each model and Appendix~\ref{app:finished} for more details), whereas swapping in the wrong letter, or a random direction, is almost never correct. See Figure~\ref{fig:heat} for a breakdown of the results according to which scripts were swapped, and Appendix~\ref{app:finished} for results on the worst performing script pairs (Greek into Hebrew or Bengali, and Georgian into Hebrew). We also implemented an alternate version of the test that allowed some imprecision in the answered letter, and found the same result (Appendix~\ref{app:finished}).

\begin{table}[t]
\centering\small
\caption{\textbf{In every finished model, the swap works across scripts and the controls do not.} Answers that give the new letter (\%), untouched words; both controls on the pairs across scripts.}
\label{tab:finished}
\setlength{\tabcolsep}{4.5pt}
\begin{tabular}{@{}lrrrr@{}}
\toprule
& \multicolumn{2}{c}{Swap} & \multicolumn{2}{c}{Controls} \\
\cmidrule(lr){2-3}\cmidrule(l){4-5}
Model & across & within & wrong key & random \\
\midrule
Mistral NeMo 12B & 95.7 & 98.5 & 0.0 & 1.1 \\
Apertus 8B & 93.6 & 98.3 & 0.0 & 2.5 \\
SmolLM3 3B & 91.9 & 97.3 & 0.1 & 3.4 \\
Gemma~4 12B & 90.2 & 96.1 & 0.3 & 2.2 \\
Qwen3 1.7B & 90.0 & 99.0 & 0.0 & 2.3 \\
Qwen3 8B & 89.8 & 98.6 & 0.0 & 1.6 \\
OLMo~3 7B & 89.7 & 99.0 & 0.1 & 1.0 \\
Qwen3 14B & 87.5 & 92.5 & 0.0 & 3.7 \\
\bottomrule
\end{tabular}
\end{table}

Chinese does not use an alphabetic script, but as an exploratory analysis we investigated whether, when a model is asked to transliterate a Chinese word into Latin characters, an inserted letter becomes the first character of the output. This does indeed happen more often than for a control, in all eight models (Appendix~\ref{app:finished}).

%% file: sections/crossmodel.tex
\section{Universal Across Models}
\label{sec:crossmodel}

We have seen (\S\ref{sec:universal}) that each of the final models treats corresponding letters in different scripts similarly. We now ask whether different models agree with each other on which letters correspond, so we can read a letter from one model and use it in another model. We also consider whether this swapping phenomenon is specific to certain kinds of models.

\paragraph{Different models agree on the correspondence.} To check this, we map activation vectors in one model (A) to those in another (B) by the linear map (found by ridge regression, separately for each depth) that best maps English words from A to B. Then the activation vector for a letter typed into A is mapped over to B and used to construct the swap-in direction in B. Averaged over all 56 ordered pairs of models, this procedure yields the correct first letter 90.2\% of the time (with a near-zero rate for a control map fitted on wrongly paired-up words; see Appendix~\ref{app:finished}). Each swap here stays within one half of the alphabet (either a, c, e, \dots\ or b, d, f, \dots). If we only train the map from A to B on English words that begin with letters of the other half, performance drops by more than half (Appendix~\ref{app:finished}), which suggests the mapping is indeed making use of similarities between a non-Latin letter and its Latin counterpart.

\begin{figure}[t]
\centering
\figorbox{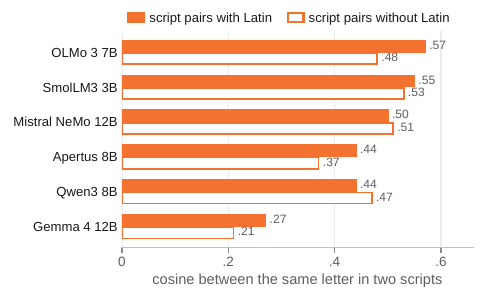}{\columnwidth}{1.15in}
\caption{\textbf{Without any edit, letters share part of their state in finished models.} Cosine between a letter's states in two scripts, each centred on its own mean, at about 70\% of depth.}
\label{fig:cosfin}
\end{figure}

\paragraph{Various kinds of models.} Swapping as described in this paper works for all eight of our final models, which come from six different labs and range in size from 1.7B to 14B parameters (see Table~\ref{tab:finished}). Even with no modification at all, corresponding letters in different scripts have some similarity to each other: the cosine similarity between corresponding letters (at around 70\% of the way through the models) is positive for all six models in which we computed it (Figure~\ref{fig:cosfin}). One of our checkpointed models (Pythia 6.9B) ends training with letters only partly corresponding (see \S\ref{sec:real}).

%% file: sections/emergence.tex
\section{When and Why Does It Develop?}
\label{sec:emergence}

Having established that in the final models, letters in different scripts correspond to each other (\S\ref{sec:universal}) in a way that even transfers across models (\S\ref{sec:crossmodel}), we can ask how this correspondence develops during pretraining, and what might cause it.

\begin{figure*}[t]
\centering
\figorbox{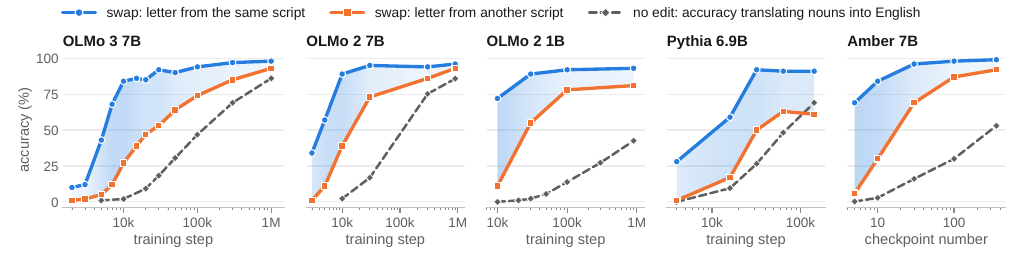}{\textwidth}{1.9in}
\caption{\textbf{Letters work in their own script first and across scripts later}, in all five runs that publish early checkpoints. Blue: the new letter is from the word's own script; orange: from another script; shading: the gap between them. Dashed grey: the unedited model translating everyday nouns into English (exploratory; Appendix~\ref{app:trans}). Amber is indexed by checkpoint number. The last OLMo~3 point is step 1M, not the finished model (Appendix~\ref{app:real}).}
\label{fig:overtraining}
\end{figure*}

\subsection{Correspondence develops first within scripts}
\label{sec:real}

For the five of the seven public model runs that include early-enough checkpoints, we can apply our swapping-in procedure to the checkpoints, for the languages considered above in \S\ref{sec:prompts}.

\paragraph{All such models show a gap.} For all these models with sufficiently early checkpoints, swapping in works better within a script than between different scripts, early in training (see Figure~\ref{fig:overtraining}). OLMo~3's step 5k checkpoint, for example, performs 38 percentage points better when swapping within scripts. OLMo~2 7B and Amber behave similarly, while for OLMo~2 1B a larger gap remains at the end, and for Pythia the final correspondence is only partial (Appendix~\ref{app:real}). The other two models, SmolLM3 and Apertus, only have checkpoints starting relatively late, but they do still show an initial gap that later closes (Appendix Table~\ref{tab:early}). Our acceptance criteria for OLMo~3, Pythia and Amber (written before evaluating on our test words) held; the one exception was a stricter criterion for the earliest OLMo~2 7B steps, which was missed by one point (Appendix~\ref{app:real}). Appendix~\ref{app:real} shows, on practice words, the results for swapping between pairs of scripts not including Latin for OLMo~3; the gap does not simply reflect edit strength. \citet{he2026readout} warn of the possibility of behaviours appearing to emerge late only because the readout that expresses them is learned late, but in this case the swapping-within-scripts behaviour has already emerged.

Both versions of swapping in emerge before the unmodified models translate simple nouns (from Russian, Greek, Arabic, Hebrew and Hindi) into English (exploratory; see Figure~\ref{fig:overtraining}, grey curve, and Appendix~\ref{app:trans}). All five models reach half the final level of between-script swapping before half the final level of translation (Appendix~\ref{app:trans}).

\begin{figure}[t]
\centering
\figorbox{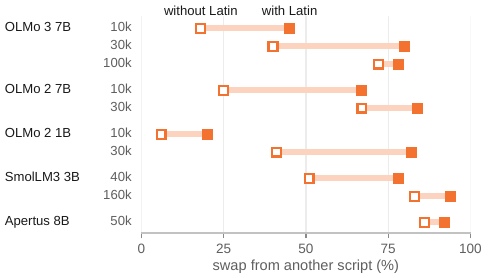}{\columnwidth}{2.1in}
\caption{\textbf{Pairs of scripts with Latin line up first.} Swap with a letter from another script at early checkpoints, for pairs of scripts that include Latin (filled) and pairs without (hollow). Pythia and Amber were scored only by script groups (Appendix~\ref{app:real}).}
\label{fig:latin}
\end{figure}

\paragraph{The first script-pairs for which swapping between scripts emerges involve Latin script.} For those models and script-pairs for which we can tell, those involving Latin script are mostly the first to allow swapping between (Figure~\ref{fig:latin}). In all seven models' earliest checkpoints where between-script swapping works at all, the scripts split into Latin, Greek and Cyrillic, which swap with each other first, and Arabic, Hebrew and Bengali, which swap with each other last (Appendix~\ref{app:real}). We noticed this pattern for the OLMo models, so this description is not predictive.

\begin{figure}[t]
\centering
\figorbox{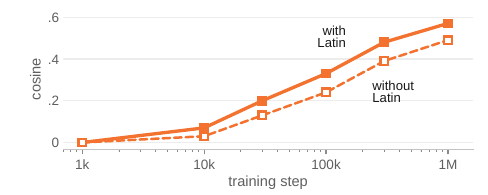}{\columnwidth}{1.42in}
\caption{\textbf{Without any edit, letters come to share part of their state over training.} The cosine of Figure~\ref{fig:cosfin}, in OLMo~3 7B.}
\label{fig:cos}
\end{figure}

OLMo~3's activations for corresponding letters come to have positive cosine similarity (as discussed in \S\ref{sec:crossmodel}, above) over the course of training, with script-pairs containing Latin script leading from step 10k onward (Figure~\ref{fig:cos}).

One factor correlated with when swapping-between emerges for a script pair is the prevalence in (a sample of) OLMo~3's data of ``bracketed'' words (a word followed, in brackets, by the corresponding word in another script), almost all of which involve the Latin script on one side. However, counts of documents containing both scripts are also correlated (Appendix~\ref{app:real}).

\subsection{Paired lines in small models make letters correspond}
\label{sec:controlled}

We have seen that during pretraining (\S\ref{sec:real}) letters come to correspond, but since we did not control the pretraining text, we cannot say why. Here we examine the correspondence of letters in small models that we pretrain from scratch.

Our small models have the same architecture as the Llama models \citep{touvron2023llama}, but with only 8 layers and width 512 (giving 34M parameters, or 38M in the case of three scripts). The tokenizer never mixes letters with other characters in one token, so that every token containing letters can be recoded. Our second script, like the token-shifted Fake-English of \citet{dufter2020identifying}, is a one-to-one cipher at the token level: each token containing letters is paired with a new twin token, but unlike in their setup, tokens for digits, punctuation and spaces are shared between the two scripts. All models are fed the same documents in the same order; they differ only in which script is used for which part of each document. Because the typed letter intervention is not very successful with these models, we instead read the letter from the bare quoted letter (which is the same token as the answer), making this task very close to simply copying a letter token. This way of reading out the letter was chosen based on seeing step 1k of training, so these experiments should be considered exploratory in this respect (Appendix~\ref{app:ctrl}).

\begin{figure}[t]
\centering
\figorbox{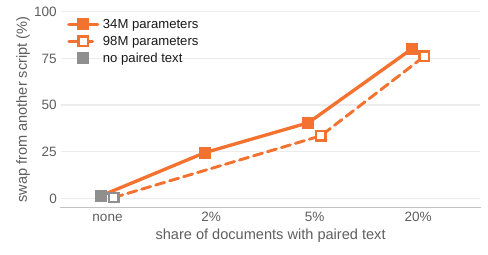}{\columnwidth}{1.7in}
\caption{\textbf{The more text is given in both scripts, the further letters line up.} Swap with a letter from another script at step 3k in small models (English in Latin, German in a cipher script), against the share of documents that give the same German text in both scripts. The two 5\% runs at 98M differ widely. Points are means over seeds.}
\label{fig:dose}
\end{figure}

\paragraph{With two scripts, more paired lines lead to more correspondence.} When one script is used for English text and the other for German, there is almost no correspondence of letters across the two scripts (with the across-script swap accuracy at most 3\% up to step 10k, even in the case where 20\% of documents alternate English and German sentences), although letters do correspond within each script. Merely having both languages in the same documents is not sufficient. But when some fraction of the German text is repeated sentence-by-sentence in the other script, then letters do correspond across scripts, and the more such paired text, the greater the correspondence (Figure~\ref{fig:dose}). With 20\% of documents paired, the across-script swap has accuracy at least 77\% at step 3k in each of the 34M seeds we tried. (Before doing these experiments, we predicted that pairing 5\% of documents would give an accuracy between those for 2\% and 20\%, and indeed it did; and 2\% paired stayed below 20\% paired to the end of training; see Appendix~\ref{app:ctrl}.)

Unpaired sentences in the other script are at best a poor and unreliable substitute. In all seeds we tried, unpaired German text written in the English script led to less correspondence than the corresponding amount of paired text (Appendix Table~\ref{tab:dose}). When unpaired German words in the German script are followed by their counterparts in the English script (in brackets), a more realistic scenario, there was only partial correspondence (Appendix~\ref{app:ctrl}).

With both scripts used for English, no paired sentences are needed to get correspondence. Letters correspond quite early whether or not the scripts share any documents (Appendix~\ref{app:ctrl}).

The above results for 34M parameters seem to hold as well for 98M parameters at step 3k (Figure~\ref{fig:dose} and Appendix~\ref{app:ctrl}).

\begin{figure}[t]
\centering
\figorbox{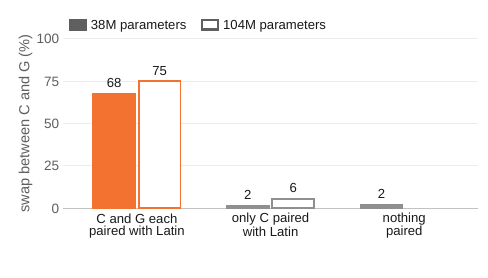}{\columnwidth}{1.9in}
\caption{\textbf{Two scripts that never share a document line up when each is paired with Latin.} Swap between ciphers C (German) and G (French) in small models at step 3k, mean over seeds.}
\label{fig:tri}
\end{figure}

\subsection{Three scripts: Latin can link two others}
\label{sec:tri}

In OLMo~3, we found (\S\ref{sec:real}) that some non-Latin scripts correspond to each other, despite the fact that almost none of the (sampled) bracketed words in its training data connect those scripts. It is known that a third shared language can link two others in translation \citep{johnson2017google} and also in a toy correspondence model \citep[App.~A.4]{hua2024mothello}. Can a shared third script link two others? Using three scripts (English in Latin script, German in cipher C and French in cipher G), with each document containing text in only one of the three languages, we find that it can. In our main setup, for 60\% of the German documents, every sentence appears first in cipher C and then in Latin, and similarly 60\% of French documents have each sentence in cipher G and then Latin, so that neither cipher C nor G is ever seen together with the other. In two baselines, only German sentences are paired (or none are).

We find (Figure~\ref{fig:tri}) that when sentences of both other languages are paired, ciphers C and G correspond to each other about as well as (in one seed) or somewhat less well than (in another seed) each corresponds with Latin. Without pairing (or only German pairing), they do not correspond. (This result met a criterion we wrote down in advance; see Appendix~\ref{app:ctrl}.) No documents contain both ciphers C and G, so the model was never shown which letters correspond, yet they do correspond via Latin. The same qualitative result holds with 104M parameters, except that one baseline (only German pairing) slightly exceeded a limit we wrote down beforehand (Appendix~\ref{app:ctrl}). We have not tested whether public models would similarly link together Arabic, Hebrew and Bengali scripts.

%% file: sections/related.tex
\section{Related work}
\label{sec:related}

\textbf{Shared development during pretraining.} Previous checkpoint-based studies have found that shared cross-lingual structure tends to develop after more language-specific representations as pretraining proceeds. This has been observed for linguistic capabilities \citep{blevins2022analyzing}, neurons \citep{zeng2024converging,riemenschneider2025crosslingual}, features \citep{inaba2025bilingual,bayazit2025crosscoding}, and sentence representations \citep{vonrad2026alignment}. However, the development need not be monotonic \citep{wang2024probing}. Concept patching in pretrained decoder models \citep{dumas2025separating} has also been applied to model checkpoints, and finds that shared concept spaces already appear quite early on \citep{korner2026meanings}. Other checkpoint studies find surface forms often learned before meanings \citep{korner2026copy,abkenar2026tracing}. None of the above works focused on single letters.

\textbf{Letters and scripts.} It is known that subword-based models can learn the letters in tokens \citep{itzhak2022spelling,kaushal2022tokens}. Causal analyses involving letters that we are aware of have been restricted to a single script \citep{chanin2024absorption,huang2023inducing}. Corresponding Latin and Cyrillic letters have been compared without intervention in small encoder models \citep{kunz2026truefriends}, and Latin and Greek letters via cosine similarities in small BERT-style character-level models trained from scratch \citep{maronikolakis2021characters}.

\textbf{Controlled pretraining settings.} Cross-lingual transfer has been found not to require shared vocabulary \citep{k2020crosslingual,conneau2020emerging}. With a token-level shifted version of English, \citet{dufter2020identifying} found parallel sentences to help words and sentences correspond. Unshifted and shifted English tokens were found not to correspond without some way of linking them \citep{gaber2026pretraining}. For decoders with all languages in the Latin script, adding parallel sentences was found not to affect final correspondence much \citep{leino2026limited}, and removing documents containing both languages mainly to affect word-level correspondence and translation quality \citep{shao2026mixed}.

\textbf{What we add} to previous work is the causal analysis of letter correspondence across scripts, its timeline, how much paired data suffices for it, and the three-script correspondence experiment. We are not aware of the order in which scripts come to correspond having been reported previously. Appendix~\ref{app:related} discusses additional related work on correspondence between different models.

%% file: sections/limitations.tex
\section{Limitations}
\label{sec:limits}

Our claims about what causes letters to line up only apply to the small models we trained from scratch (up to 104M parameters), and for these models, each non-Latin script was simply a one-to-one cipher of the Latin script, with the same tokenization, unlike real pairs of scripts. Also, for these models, we only settled on how to read out the letter after looking at step 1k of training. Finally, pairing sentences as we did is quite close to simply teaching the model the letter correspondences directly, and the more realistic bracketed-word scenario resulted in less correspondence. For public models, all we have established about how this develops is the timeline and order in which scripts come to correspond, and it might still depend on letter frequencies (Appendix~\ref{app:real}).

Corresponding letters do not share all of their information with each other. And the switch is not completely clean, as it can also change the last letter (Appendix~\ref{app:finished}). There's only one question in the test, about the first letter, and in the case of the public models it's always posed in English, so this only tests scripts with letters (that is, alphabets, abjads and abugidas, but not syllabaries or logographic scripts) and only those letters in each script that correspond to some letter in the other script and also appear at the start of some test word, which is not much of the alphabet outside of the Latin script (Appendix~\ref{app:letters}). The checkpoint evaluation allows a small number of ``near-miss'' letters (described in Appendix~\ref{app:strict}). Some incorrect predictions do occur (Appendices~\ref{app:real} and~\ref{app:ctrl}).

%% file: sections/conclusion.tex
\section{Conclusion}
\label{sec:conclusion}

There is no information in ``\raisebox{-0.01em}{\includegraphics[height=0.726em]{figs_v2/cyr_be_lc.pdf}}'' to indicate that it corresponds to ``b''. And yet, the large language models learn this correspondence. In all eight of the finished models we tested, when you steer toward a letter from one script, the first letter that the model gives you for words in other scripts usually corresponds to your letter, even when your letter comes from another model. This is despite the fact that letters still don't share all their information, and the Pythia model does not end pretraining with all its letters fully lined up. Over the course of pretraining, it seems that letters first get lined up within each script, and later across scripts. And scripts mostly get lined up with the Latin script before they get lined up with each other. Small models trained from scratch with different languages in different scripts do have their letters lined up by texts given in both scripts, and lined up more as there is more such text, and better than by the same amount of text not pairing the two scripts. Even two scripts not seen together can be lined up if both are paired with Latin.

%% file: sections/appendix.tex
\section{Method details}
\label{app:method}

The swap sets one coordinate to a target, an affine edit along one direction \citep{marshall2024refusal}, related to interchange interventions \citep{geiger2021causal}. The wrong key gives the new letter in 0--3\% of answers in the checkpoint experiments, 0.0--0.3\% in the finished models and 0--5\% in the small models from step 1k on; the random direction gives 1.0--3.7\% in the finished models (Table~\ref{tab:finished}). In the public models the new letter is never one that sounds like the word's own letter. In the eight finished models (40 English and 40 Russian practice words, letters from four other scripts), the average states of English words that begin with the new letter and with the word's own letter differ along $u$ by 0.09--0.30 of the full move, so the move is about 3--12 times that distance.

\section{Finished models: details}
\label{app:finished}

\paragraph{Letters tested.}\label{app:letters} A pair of scripts can test only letters that have a match in both scripts and begin at least one test word. In the finished-model tests a single pair of giver script and word language has 5 to 17 new letters (8 in the median pair).

The finished-model tests use letters from eight scripts, the six of the checkpoint experiments plus Devanagari and Georgian, swapped into words of English, Russian, Ukrainian, Greek, Hebrew, Persian, Bengali and Tamil: 56 across-script pairs of giver script and word language. The letter table of this test had no vowels for Bengali and Tamil when the untouched words were first scored, so 784 of 20,431 answers could not count; we fixed the table after that run, which raised every model's score by 2.9--3.8 points (OLMo~3: 86.7\% to 89.7\%). Partly because this test scores more strictly than the checkpoint experiments, OLMo~3 gives 89.7\% here and 93\% in the checkpoint experiments; the alternate version of the test, which also accepts close letters, gives 87--94\% in all eight models. In each model, at least 47 of the 56 across-script pairs give the new letter in at least 80\% of answers; averaged over the eight models, every pair does except Georgian letters on Hebrew words (55\%), Greek on Hebrew (65\%) and Greek on Bengali (65\%). The 90.2\% of \S\ref{sec:crossmodel} is the average over all 56 model pairs (lowest 73\%, Qwen3 14B into Apertus; highest 97\%). A map fitted on wrongly paired words gives 1.8\% (0--5\%). Each swap stays within one half of the alphabet in all three maps; the map fitted only on English words that begin with letters of the other half gives 32.9\% (1--77\% across model pairs). In the Chinese test each letter's state is the average state of English words that begin with it. Across the eight models, the new letter becomes the first letter of the answer in 29--66\% of cases, against 1--4\% for the control. When a model is asked for the \emph{last} letter instead of the first, on the untouched words of the finished-model tests the edit brings in the new letter in 15--49\% of answers in all eight models (random direction 4--5\%).

\section{Public models: further checks}
\label{app:real}

\begin{table}[ht]
\centering\small
\setlength{\tabcolsep}{2.5pt}
\caption{Letter swap within (same) and across scripts at an early checkpoint of each run, and across scripts at the last one. Untouched words; gap with 95\% interval where given (computed from unrounded values, so some differ by 1 from the columns). Amber's last checkpoint is 358.}
\label{tab:early}
\begin{tabular}{@{}llrrrr@{}}
\toprule
Run & Step & Same & Across & Gap & Last, across \\
\midrule
OLMo~3 7B & 5k & 43 & 5 & +38 [26,\,52] & 93 \\
OLMo~3 7B & 10k & 84 & 27 & +58 [43,\,70] & 93 \\
OLMo~2 7B & 10k & 89 & 39 & +50 [35,\,63] & 93 (900k) \\
OLMo~2 1B & 10k & 72 & 11 & +61 [43,\,76] & 81 (900k) \\
Pythia 6.9B & 16k & 59 & 17 & +42 & 61 \\
Amber 7B & ckpt 5 & 69 & 6 & +63 & 92 \\
\midrule
SmolLM3 3B & 40k & 96 & 60 & +36 [27,\,44] & 94 \\
Apertus 8B & 50k & 99 & 88 & +12 [6,\,18] & 98 \\
\bottomrule
\end{tabular}
\end{table}

\paragraph{Values over training.} In OLMo~3 the swap works 97\% of the time within a script and 93\% across scripts in the finished model (98\% and 93\% at step 1M, the last point of Figure~\ref{fig:overtraining}). OLMo~2 1B ends at 93\% and 81\%, and Pythia at 91\% and 61\%.

\paragraph{Rules written in advance.} For OLMo~3, written before running the untouched words: within above across at steps 10k and 30k with intervals apart, and within 10 points of each other when finished. It held. For Pythia and Amber, written before scoring them: at the first checkpoint where the within-script swap reaches 40\%, the across-script swap is at least 25 points lower. Both met it. A stricter rule for the earliest OLMo~2 7B steps (within at least 40 while across stays under 10) was missed by one point (step 3k: 34 vs.\ 1; 5k: 57 vs.\ 11).

\paragraph{Edit strength.} We reran the swap in OLMo~3 at 0.5, 1, 2 and 4 times the normal move (30 practice words per language). Pairs of scripts without Latin still give only 2\% (step 5k) and 22\% (10k) at their best strength, while the same script gives 43\% and 77\% in this check.

\paragraph{Script groups.} The gaps between the first and last script group (\S\ref{sec:real}), with intervals: OLMo~3 10k +49 [26, 68], Pythia 16k +47 [27, 64], Amber checkpoint 10 +46 [20, 66], OLMo~2 7B 10k +50 [25, 70], OLMo~2 1B 10k +33 [17, 48], SmolLM3 40k +41 [25, 59] and Apertus 50k +14 [4, 32].

\paragraph{Bracketed pairs.} The sample of OLMo~3's training mix is 199 shards (3.55M documents): Latin--Greek 5,802 pairs, Cyrillic--Greek 4, every other pair without Latin 0. These counts correlate with how early a pair of scripts lines up (partial rank correlation, with the rarer script's letter count held fixed, +0.76 at step 10k, +0.73 at 20k; the rule was written before counting), but a plain count of documents with both scripts predicts just as well (+0.74, +0.78).

\paragraph{Close letters.}\label{app:strict}
The table of letter names used for the checkpoints also accepts a few close letters: over all checkpoints of the five runs, 205 accepted answers, 132 of them Hebrew shin for s, where the stricter table expects samekh, the rest mostly Bengali retroflex d for d (37) and Greek theta for t (14).

\paragraph{Letter frequency.} How frequent a letter is could still matter: for a ten times more frequent letter, effects of about 20 points either way on the swap remain possible.

\paragraph{Translation over training.}\label{app:trans}
For the grey line of Figure~\ref{fig:overtraining} we ask the unedited model for the English word for 80 everyday nouns, each given in Russian, Greek, Arabic, Hebrew and Hindi: 400 questions per checkpoint, the same ones at every checkpoint. The across-script swap reaches half of its last value at step 20k in OLMo~3, against 100k for translation, at 30k against 300k in both OLMo~2 models, at 32k against 64k in Pythia, and at checkpoint 30 against 100 in Amber. The comparison was made after the letter results were known and is exploratory.

\section{Controlled runs: details}
\label{app:ctrl}

\paragraph{Letter source.} The planned letter sources barely work in these small models, even within a script (typed letter 14--40\%; the average state of words that begin with the letter, 3--7\%; both at step 10k or later). Reading the bare letter in the word's place, and $\bar m$ at the first token of the test words in the prompt, was added after seeing step 1k; the rest of the edit rule and the acceptance criteria are as written beforehand.

\paragraph{Runs.} Reference runs write English in both scripts, with and without shared documents; their letters line up within 1--2k steps. Three scripts, English in Latin, German in cipher C and French (accents folded) in cipher G, each document English, German or French with equal chance: \textbf{tripar} pairs 60\% of German documents with Latin and 60\% of French documents; \textbf{trihalf} pairs only German; \textbf{trisep} pairs nothing.

\paragraph{Two languages, run by run.} In sepde and mixde (Table~\ref{tab:dose}) the across-script swap stays at 0--3\% in both seeds (seed 0 through step 10k). At the end of the schedule (step 10k, seed 0 only), 2\% paired gives 34\% against 90\% for 20\% paired, while sepde and mixde give 0--1\%. Our prediction that 20\% unpaired German (lat20de) would line up like the runs where both scripts write English failed.

\paragraph{Three scripts, run by run.} The rule, written before any result: by step 3k, the C--G swap at least 30\%, with the wrong key at most 5\%, when both are paired, and at most 5\% in both controls. At step 3k, tripar gives 68\% and 67\% (wrong key 2 and 1), trihalf 1\% and 2\%, and trisep 2\% (one seed). C and G line up with each other about as strongly as each does with Latin in seed 0 (Latin--C 69\%, Latin--G 66\%) and somewhat less in seed 1 (76\% and 72\% against 67\%).

\paragraph{Unpaired text and bracketed words.} With 20\% unpaired German, one run is at 10\% by step 6k and another at 62\%. Bracketed words (word10de) give about 40\% later in training.

\paragraph{Second seeds.} A second seed (new data order, new script draws, new starting weights) was predicted to land within about 10 points of the first at matched steps. It did for no paired text, 20\% paired, 2\% paired, 2\% unpaired and shared documents; 5\% paired (13 points) and bracketed words (17) were a little over. 20\% unpaired did not repeat (previous paragraph). Running the same seed again moves bracketed words by up to 11 points, a rough size for run-to-run noise.

\begin{table}[ht]
\centering\small
\caption{Across-script swap (\%) at step 3k, two seeds, and at 98M.}
\label{tab:dose}
\begin{tabular}{@{}llrrr@{}}
\toprule
Text in both scripts & Arm & Seed 0 & Seed 1 & 98M, seed 0 / 1 \\
\midrule
none & sepde & 0 & 3 & 0 / 1 \\
2\%, unpaired & lat02de & 1 & 0 & -- \\
20\%, unpaired & lat20de & 5 & 24 & -- \\
2\%, paired & par02de & 21 & 28 & -- \\
5\%, paired & par05de & 47 & 34 & 16 / 51 \\
20\%, paired & parde & 83 & 77 & 78 / 74 \\
bracketed words, 20\% of documents & word10de & 35 & 32 & 13 / 28 \\
shared documents, no paired text & mixde & 1 & 1 & -- \\
\bottomrule
\end{tabular}
\end{table}

\paragraph{98M and 104M.} The main arms were repeated with 12 layers and width 768 (98M parameters with two scripts, 104M with three; learning rate $10^{-3}$ instead of $1.5\times10^{-3}$, otherwise unchanged), run to step 5k on the same 10,000-step schedule; rules were the same bars as in the smaller runs, called at step 3k. Three scripts: tripar 71 and 79, trihalf 6 and 5 (control bar $\le$5 missed by 1 point in seed 0). 5\% paired 16 and 51 (the bar set beforehand, at least 10 points above no paired text and at least 10 below 20\% paired, was met in both seeds); bracketed words 13 and 28 (bar $\ge$15 missed by 2 points in seed 0). Seed 0 of both of these arms has a weak within-script score at step 3k (56 for 5\% paired and 50 for bracketed words, against 72--83 in the other two-language runs), so the swap measures those models less well.

\paragraph{Does the script paired more line up first? (triord).} As tripar, but French is paired with Latin a quarter as often as German (15\% vs.\ 60\% of their documents). Rule written beforehand: at steps 2k and 3k in both seeds, Latin--German at least 15 points above Latin--French. Not met: the gap was 3--12 points over four seeds. French is behind German at every step in all four seeds.

\section{More related work}
\label{app:related}

\textbf{Between models.} Learned maps have moved steering vectors between models of the same family and activations between families with similar tokenizers \citep{oozeer2025activation}, causal edits for variable binding \citep{xu2026binding}, and, with a rotation fitted on parallel sentences, facts between separately trained monolingual models of different languages \citep{zhou2026alignment}. The last one or two layers of separately trained models can sometimes be aligned with a linear map, more easily when their tokenizers overlap \citep{gorbett2026ventriloquist}; our letter map works at 30--80\% depth.